\documentclass[conference]{IEEEtran} 
\usepackage{amsmath}
\usepackage{booktabs}
\usepackage{multirow}
\usepackage{amssymb}
\usepackage{graphicx}
\usepackage{cite} 
\usepackage[hidelinks]{hyperref} 

\begin{document}
\title{T-HETTRANSFORMER: CONTINUOUS-TIME DYNAMIC HETEROGENEOUS GRAPH LEARNING FOR EARLY MISINFORMATION IDENTIFICATION}
\author{Sivaprakash Kumma Mani - Senior Member IEEE, Meenakshi M}
\maketitle

\begin{abstract}
The rapid proliferation of fake news on social media platforms presents significant challenges to public trust, political stability, and social cohesion. Recent advancements in fake news detection leverage Heterogeneous Graph Neural Networks (HGNNs) and Transformer-based models to capture multi-modal entity content and complex social interaction topologies \cite{zhang2019heterogeneous}. However, existing static heterogeneous architectures assume complete propagation cascades aggregated over extended time windows, rendering them ineffective during the critical early stages of misinformation dissemination before an article goes viral \cite{perez2018automatic}.

In this paper, we propose \textbf{T-HetTransformer}, a continuous-time dynamic heterogeneous graph transformer framework designed for early-stage fake news detection \cite{li2022hettransformer}. T-HetTransformer integrates a continuous-time functional event stream extractor into an encoder-decoder transformer topology, jointly modeling multi-modal entity semantics, complex network heterogeneity, and continuous-time cascade velocities \cite{xu2020inductive}. By incorporating a temporal-aware attention decay mechanism, our architecture prioritizes urgent, early-stage engagement burstiness while mitigating the noise of stale, long-term historical connections \cite{rossi2020tgn}.

Comprehensive experiments on three real-world benchmark datasets---PolitiFact, GossipCop, and PHEME---demonstrate that T-HetTransformer achieves state-of-the-art performance, outperforming competitive content-based, static heterogeneous graph, and continuous-time dynamic baselines \cite{shu2020fakenewsnet}. Crucially, under restricted early detection windows ($\tau \le 3$ hours post-publication), T-HetTransformer maintains superior classification accuracy and Macro-F1 scores, proving its efficacy as a real-time mitigation system \cite{bian2020bidirectional}.
\end{abstract}


\section{Introduction}

In the contemporary media ecosystem, social platforms serve as primary conduits for news consumption. However, the open, low-cost nature of social networks facilitates the unchecked spread of fake news---intentionally deceptive articles designed to mislead readers. The real-world consequences of unchecked digital misinformation range from financial market manipulation and public health crises to political polarization. Consequently, automated, accurate, and rapid fake news detection systems are critical for social media platforms.

Detecting fake news solely from textual or visual content is increasingly difficult. Modern deceptive content frequently mimics professional journalistic styles and generates synthetic images, rendering standard Natural Language Processing (NLP) classifiers vulnerable. To overcome this, recent literature incorporates social context---the structural ecosystem of retweets, replies, user profiles, and publisher relationships surrounding a news item. Because social entities (e.g., News, Posts, Users, Publishers) and interactions (e.g., repost, author, follow) possess distinct semantics, researchers frame social platforms as Heterogeneous Graphs.

Graph Neural Networks (GNNs) and Transformer-based variants such as Heterogeneous Graph Transformer (HGT)~\cite{zhang2019heterogeneous} and HetTransformer~\cite{li2022hettransformer} have demonstrated remarkable success in learning joint structural and semantic representations across multi-typed social entities. By employing encoder-decoder transformer modules, these models aggregate multi-modal node attributes along with global propagation patterns to classify news credibility. Despite their success, existing heterogeneous graph models suffer from a fundamental limitation: they operate on static snapshot graphs aggregated over fixed historical windows. In practical deployment scenarios, constructing a full static propagation graph requires waiting days or weeks until a news cascade matures. By the time a static graph model aggregates sufficient structural context, the fake news item has already achieved viral dissemination, inflicting irreversible harm. Effective intervention requires early detection---flagging deceptive content within the initial hours post-publication when interaction data is extremely sparse.

Early detection presents two distinct challenges:
\begin{enumerate}
    \item \textbf{Temporal Velocity Discrimination:} Real and fake news display markedly different temporal diffusion rates during their nascent stages. Fake news frequently triggers rapid, emotionally charged bursts of retweets from newly registered or unverified accounts within the first 1 to 3 hours, whereas legitimate news exhibits a measured, organic growth curve. Static heterogeneous graphs collapse these continuous interaction timestamps, losing crucial temporal velocity signals.
    \item \textbf{Dynamic Topological Evolution:} Social networks continuously evolve as asynchronous event streams $e = (u, v, r, t)$. Standard Graph Transformers struggle to process continuous-time edge formations without either over-smoothing early sparse graphs or over-weighting stale historical connections.
\end{enumerate}

To address these challenges, we introduce \textbf{T-HetTransformer} (Temporal Heterogeneous Transformer), an end-to-end continuous-time dynamic framework engineered for early fake news detection. The T-HetTransformer combines continuous-time functional encodings (based on Bochner's theorem) with an encoder-decoder transformer architecture. It models continuous-time interaction streams while preserving multi-modal feature fusion across heterogeneous entity types.

Our primary contributions are summarized as follows:
\begin{itemize}
    \item \textbf{Continuous-Time Heterogeneous Formulation:} We formally define early fake news detection as a continuous-time event stream learning problem on heterogeneous networks, bridging the gap between temporal point processes and multi-typed structural transformers.
    \item \textbf{Temporal-Aware Attention Mechanism:} We introduce a learnable continuous-time attention decay module into the transformer encoder-decoder pipeline, dynamically balancing early-stage topological burstiness against long-term structural context.
    \item \textbf{Superior Early-Stage Efficacy:} We conduct rigorous chronological evaluations on three benchmark datasets (PolitiFact, GossipCop, and PHEME). T-HetTransformer significantly outperforms state-of-the-art baselines, achieving high classification Macro-F1 scores under restricted observation windows as short as 1 hour post-publication.
\end{itemize}

\section{Related Work}

Our work intersects three primary research domains: fake news detection, static heterogeneous graph learning (particularly transformer-based architectures), and continuous-time dynamic graph representation learning. This section reviews the existing literature in these areas and highlights the critical gaps that our approach addresses.

\subsection{Fake News Detection Methods}

Early research in automatic misinformation detection relied heavily on hand-crafted linguistic features~\cite{perezrosas2017automatic} and user profile metadata combined with classical machine learning classifiers such as Decision Trees~\cite{perezrosas2017automatic} and Support Vector Machines~\cite{conroy2015automatic, horne2017just}. Although interpretable, these feature-engineering approaches are brittle, dataset-specific, and require extensive domain expertise.

With the advent of deep learning, researchers shifted towards neural content encoders to capture semantic representations directly from text and images. Recurrent Neural Networks (RNNs, LSTMs)~\cite{ma2016detecting, jin2017multimodal}, Convolutional Neural Networks (CNNs)~\cite{wang2017liar, wang2018eann}, and Recursive Neural Networks (RvNNs)~\cite{ma2018rumor} improved textual and multi-modal feature extraction. More recently, large pre-trained language models such as BERT and RoBERTa~\cite{liu2019roberta} have achieved strong performance by fine-tuning on news content (e.g., exBAKE~\cite{jwa2019exbake}). However, pure content-based approaches remain vulnerable to sophisticated text generation that mimics professional writing styles, as they ignore the broader social context and propagation structure.

\subsection{Graph Neural Networks and Static Heterogeneous Transformers}

Recognizing that misinformation spreads through different social topologies, the researchers introduced graph-oriented models to capture interaction structures~\cite{bian2020bidirectional,zhang2019heterogeneous,hu2020hgt,li2022hettransformer}. Homogeneous graph convolutional networks (GCNs) treat all nodes and edges uniformly, failing to capture the complex, multi-typed entities inherent in social platforms (e.g. news articles, posts, users, publishers).

To address this, Heterogeneous Graph Neural Networks (HetGNN) such as GLAN~\cite{zhang2019heterogeneous, hu2020hgt}, HMGNN~\cite{zhu2020heterogeneous} and HetGNN~\cite{zhang2019heterogeneous} model diverse node and edge types using meta-paths or hierarchical aggregations. However, meta-path selection often requires manual tuning and domain expertise, limiting cross-dataset generalizability.

Recently, Transformer architectures have been adapted for graph-structured data. Hu et al. proposed the Heterogeneous Graph Transformer (HGT)~\cite{zhang2019heterogeneous}, using encoder-only transformer layers with type-specific parameterizations for web-scale graphs. Building upon this paradigm, Li et al. proposed HetTransformer~\cite{li2022hettransformer}, specifically tailoring an encoder-decoder transformer structure to model multi-modal semantics alongside global propagation patterns for fake news detection. Although effective, these architectures assume a static graph topology aggregated over fixed historical windows, overlooking the critical dimension of time.

\subsection{Continuous-Time Dynamic Graph Networks}

In parallel, dynamic graph learning has evolved to capture evolving topologies. Discrete-time dynamic graph models process graph snapshots sequentially using recurrent or temporal graph convolutional layers. However, they struggle with high-frequency, irregular event streams characteristic of social media cascades.

To overcome this, continuous-time dynamic graph networks (CTDGNs) model interactions as asynchronous timestamped event streams $e_{ij} = (u, v, t, r)$. Frameworks such as Temporal Graph Attention (TGAT)~\cite{xu2020tgat}, Temporal Graph Networks (TGN)~\cite{rossi2020tgn}, and continuous-time memory models integrate temporal point processes and Bochner-based time encodings to update node states continuously. Despite their success in financial fraud detection and general link prediction, applying continuous-time dynamic modeling to heterogeneous, multi-modal social networks for early-stage fake news detection remains largely unexplored.

\subsection{Summary of the Research Gap}

Existing static heterogeneous transformers (such as HetTransformer~\cite{li2022hettransformer}) excel at capturing rich multi-modal semantics and complex multi-typed structural dependencies, but fail to track how cascades evolve over time. Conversely, continuous-time dynamic graph networks capture temporal nuances but typically lack the capacity to process rich multi-modal text/image contents and complex entity heterogeneity required for misinformation analysis. Our work bridges this gap by unifying continuous-time dynamic event modeling with an encoder-decoder heterogeneous transformer architecture tailored for early fake news detection.

\section{Methodology}

In this section, we present the architecture of \textbf{T-HetTransformer}, our continuous-time dynamic heterogeneous transformer framework designed for early fake news detection. An overview of our approach involves three core components:
\begin{itemize}
    \item \textbf{Multi-modal Content and Attribute Encoder:} Captures semantic representations from textual, visual, and metadata attributes.
    \item \textbf{Continuous-Time Dynamic Event Stream Extractor:} Models fine-grained temporal interactions and cascade velocities.
    \item \textbf{Temporal-Aware Heterogeneous Encoder-Decoder Transformer Aggregator:} Fuses multi-typed entity relations with temporal attention decay.
\end{itemize}

\subsection{Problem Definition and Continuous-Time Interaction Space}

Let a dynamic heterogeneous social network be represented as a continuous-time event stream $\mathcal{G} = (V, \mathcal{E})$, where the node set $V = \mathcal{N} \cup \mathcal{P} \cup \mathcal{U}$ denotes news articles, social posts, and users, respectively. Unlike static formulations that aggregate interactions into a fixed adjacency matrix, each interaction or propagation link is recorded as a timestamped event:
\begin{equation}
e_{ij}(t) = (v_i, v_j, r, t),
\end{equation}
where $v_i, v_j \in V$ are the interacting entities, $r \in \mathcal{R}$ is the relation type (e.g., repost, author, follow), and $t$ represents the exact continuous timestamp of the interaction relative to the news publication time $t_0$ (i.e., $\Delta t = t - t_0$).

The goal of early fake news detection is to learn a mapping function that predicts the credibility label $y_n \in \{0, 1\}$ of a target news node $n \in \mathcal{N}$ strictly within an early observation window $\Delta t \le \tau$ (e.g., $\tau = 1\text{ hour}$ or $3\text{ hours}$ post-publication).

\begin{figure}[htbp]
    \centering
    \includegraphics[width=0.8\linewidth]{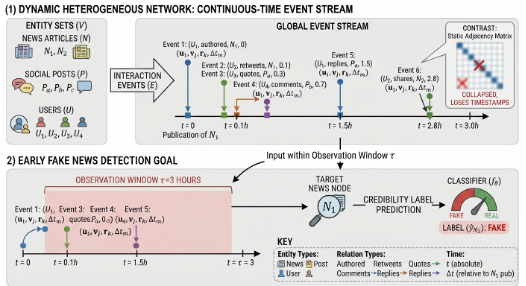}
    \caption{Dynamic Heterogeneous network: continuous-time event stream }
    \label{fig:Image-1}
\end{figure}

\subsection{Multi-Modal Content and Attribute Encoding}

Social media entities carry heterogeneous multi-modal features. We preserve and extend content encoders established in prior architectures:
\begin{enumerate}
    \item \textbf{Text Encoding:} We fine-tune a RoBERTa model~\cite{liu2019roberta} to generate dense embeddings for textual descriptions in posts, user profiles, and news articles, coupled with a T5 encoder~\cite{raffel2019t5} for deep semantic abstraction of news content.
    \item \textbf{Visual Encoding:} A pre-trained visual backbone (e.g., ResNet~\cite{he2016deep}) extracts visual feature vectors from images embedded within news articles or posts.
    \item \textbf{Attribute Encoding:} Discrete and numerical user profile features (e.g., follower counts, verification status) are projected into unified latent spaces via type-specific linear transformations.
\end{enumerate}

To fuse multi-modal attributes within a single node while respecting node-type heterogeneity, we apply type-specific projection matrices $M_{\phi_i}^{k} \in \mathbb{R}^{d \times d_{ik}}$ and multi-head self-attention mechanisms over the node's local neighborhood.

\subsection{Continuous-Time Dynamic Event Stream Extractor}

To capture how information cascades propagate at varying velocities, we replace traditional random-walk static neighbor samplers with a temporal-aware event stream extractor. For a target news node $n$, we extract its historical interaction sequence ordered chronologically by timestamp $t$:
\begin{equation}
\begin{aligned}
&\mathcal{S}_n = \{(v_1, r_1, t_1), (v_2, r_2, t_2), \dots, (v_m, r_m, t_m)\} \\
&\text{subject to } t_m \le t_0 + \tau.
\end{aligned}
\end{equation}

To incorporate continuous time into the structural sequence, we map the relative time delta $\Delta t_j = t_j - t_0$ into a high-dimensional vector space using a continuous-time functional encoding (leveraging Bochner's theorem):
\begin{equation}
\begin{split}
\phi(\Delta t_j) = \big[&\cos(\omega_1 \Delta t_j), \sin(\omega_1 \Delta t_j), \\
&\dots, \cos(\omega_D \Delta t_j), \sin(\omega_D \Delta t_j)\big]^{\top}.
\end{split}
\end{equation}

The temporal feature is then fused directly with the structural entity embedding $\mathbf{e}_j$ via element-wise modulation (or concatenation):
\begin{equation}
\tilde{\mathbf{e}}_j(t_j) = \mathbf{e}_j \odot \phi(\Delta t_j).
\end{equation}

This allows the model to differentiate between rapid, highly correlated emotional outbursts (common in fake news cascades) and measured, organic engagement progressions (common in real news).

\begin{figure}[htbp]
    \centering
    \includegraphics[width=0.8\linewidth]{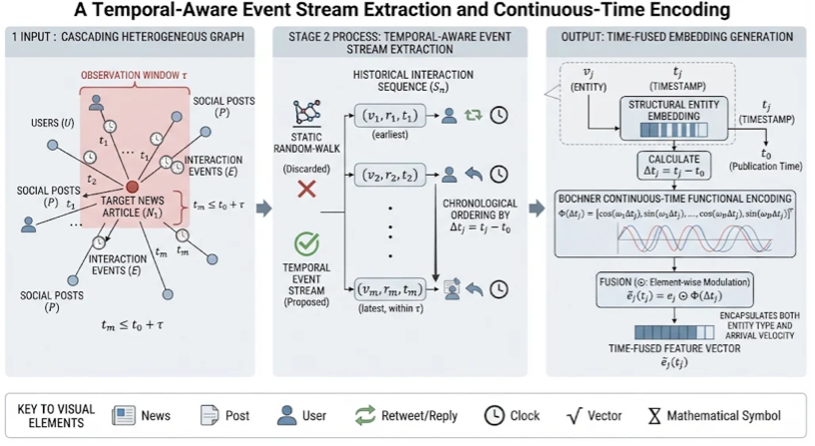}
    \caption{ Temporal Aware Event Stream Extraction and Continuous-time encoding }
    \label{fig:Image-2}
\end{figure}

\subsection{Temporal-Aware Heterogeneous Encoder-Decoder Transformer Aggregator}

Building upon the encoder-decoder transformer structure, we adapt the attention mechanism to jointly weigh structural heterogeneity (node/edge types) and temporal proximity.

\subsubsection{Temporal-Aware Multi-Head Attention}
In the transformer encoder, the queries ($Q$), keys ($K$), and values ($V$) incorporate type-specific parameterizations alongside a temporal decay function $\alpha(\Delta t)$ that diminishes the influence of stale interactions outside the early detection window:
\begin{equation}
\operatorname{Attention}(Q, K, V, \Delta t) = \operatorname{Softmax}\!\left(\frac{QK^{\top}}{\sqrt{d_k}} \odot \alpha(\Delta t)\right)V,
\end{equation}
where $\alpha(\Delta t) = \exp(-\lambda \Delta t)$ acts as a decay function governing temporal relevance.

\subsubsection{Encoder-Decoder Propagation Modeling}
\begin{itemize}
    \item \textbf{Transformer Encoder:} Processes the sequence of temporally modulated heterogeneous neighbor embeddings $\tilde{H}_{\mathrm{enc}}^{(i)}$ corresponding to the target news node and its surrounding multi-typed environment (posts, users, and connected entities).
    \item \textbf{Transformer Decoder:} Takes the target news representation and its inherent news-type neighbors $H_{\mathrm{dec}}^{(i)}$, decoding the global propagation dynamics extracted by the encoder to refine the final semantic representation.
\end{itemize}

\subsection{Model Training and Optimization}

The final output representation $\mathrm{Rep}_{n_i}$ generated by the transformer decoder is passed through a fully connected classification head with a ReLU activation and a Sigmoid function:
\begin{equation}
\hat{y}_i = \sigma\!\left(\operatorname{ReLU}\!\left(\mathrm{Rep}_{n_i} W_{\mathrm{out}} + b_{\mathrm{out}}\right)\right).
\end{equation}

The model is optimized end-to-end by minimizing binary cross-entropy loss over the training set:
\begin{equation}
\mathcal{J} = -\sum_{i} \Big[ y_i \log(\hat{y}_i) + (1 - y_i) \log(1 - \hat{y}_i) \Big].
\end{equation}

\begin{figure}[htbp]
    \centering
    \includegraphics[width=0.8\linewidth]{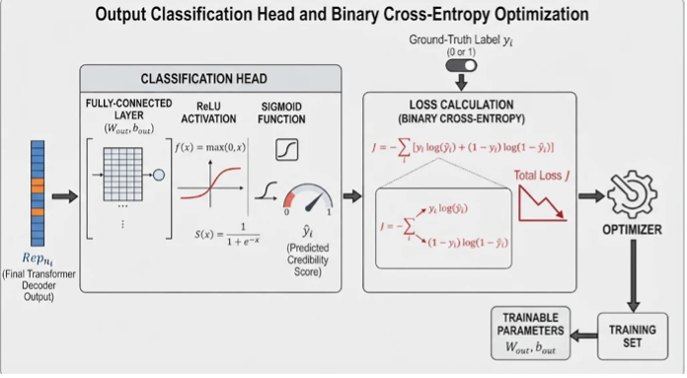}
    \caption{ Output Classification Head and Binary Cross-Entropy Optimization }
    \label{fig:Image-4}
\end{figure}

\section{Experiments and Evaluation}

In this section, we conduct empirical evaluations to address four core research questions:
\begin{itemize}
    \item \textbf{RQ1 (Detection Efficacy):} How does \textbf{T-HetTransformer} perform against state-of-the-art static and dynamic baselines when given full post-publication context?
    \item \textbf{RQ2 (Early Detection Capability):} How robustly does \textbf{T-HetTransformer} classify misinformation under restricted early observation windows (e.g., $\tau \in \{1\text{h}, 3\text{h}, 6\text{h}, 12\text{h}\}$ post-publication)?
    \item \textbf{RQ3 (Ablation Analysis):} What are the individual contributions of the continuous-time event stream encoder, the temporal attention mechanism, and the decoder structure to overall performance?
    \item \textbf{RQ4 (Parameter Sensitivity):} How do key hyper-parameters---such as the temporal decay rate $\lambda$ and temporal window cutoff $\tau$---impact detection latency and accuracy?
\end{itemize}

\subsection{Benchmark Datasets}

We evaluate our model on three widely adopted, public multi-modal benchmark datasets containing rich temporal interaction context:
\begin{enumerate}
    \item \textbf{PolitiFact (FakeNewsNet)~\cite{shu2019fakenewsnet}:} Features political news verified by fact-checkers, accompanied by social context (tweets, retweets, user profiles, and precise interaction timestamps).
    \item \textbf{GossipCop (FakeNewsNet)~\cite{shu2019fakenewsnet}:} Contains celebrity and entertainment stories, providing a large-scale evaluation setting with dense, rapid social media propagation dynamics.
    \item \textbf{PHEME~\cite{zubiaga2016analysing}:} A benchmark dataset composed of Twitter conversation threads surrounding breaking news events, annotated with post-level timestamps for veracity classification.
\end{enumerate}

\begin{table}[t]
\centering
\caption{Statistics of Benchmark Datasets Used in Experiments.}
\label{tab:datasets}
\resizebox{\columnwidth}{!}{%
\begin{tabular}{lccccc}
\toprule
Dataset & \#Real News & \#Fake News & Total News & \#Posts / Tweets & \#Users \\
\midrule
PolitiFact & 624 & 432 & 1,056 & $\sim$564,129 & $\sim$345,440 \\
GossipCop & 16,817 & 5,323 & 22,140 & $\sim$1,396,548 & $\sim$345,292 \\
PHEME & 4,023 & 2,402 & 6,425 & $\sim$98,929 & $\sim$51,043 \\
\bottomrule
\end{tabular}%
}
\end{table}

\subsection{Experimental Setup and Temporal Dataset Splits}

To prevent temporal data leakage (a common pitfall where future event cascades leak into historical training data), we avoid standard random $k$-fold cross-validation. Instead, we implement a strict chronological split:
\begin{itemize}
    \item \textbf{Training Set (70\%):} News articles published earliest in the timeline.
    \item \textbf{Validation Set (10\%):} Chronologically subsequent news items for hyper-parameter tuning.
    \item \textbf{Test Set (20\%):} The most recent news items in time.
\end{itemize}

\subsubsection{Early Detection Simulation Setup}
To test early detection capability (RQ2), we create masked dynamic graph snapshots $\mathcal{G}_{\tau} = (V, \mathcal{E}_{\tau})$ by filtering out all interactions that occurred after time $t_0 + \tau$, where $t_0$ is the publication timestamp of the root news item:
\begin{equation}
\mathcal{E}_{\tau} = \big\{ e_{ij}(t) \in \mathcal{E} \;\big|\; t - t_0 \le \tau \big\}.
\end{equation}
We evaluate all models under observation cutoffs of $\tau \in \{1\text{ hour}, 3\text{ hours}, 6\text{ hours}, 12\text{ hours}, \text{Full}\}$ post-publication.

\subsection{Baseline Comparisons}

We compare \textbf{T-HetTransformer} against three distinct families of baselines in our current evaluation suite:
\begin{enumerate}
    \item \textbf{Content-Only Models (No Graph Structure):}
    \begin{itemize}
        \item \textbf{RoBERTa~\cite{liu2019roberta}:} Fine-tuned transformer capturing textual semantic features from the news body and initial posts.
        \item \textbf{exBAKE~\cite{jwa2019exbake}:} BERT-based model specifically fine-tuned for misinformation detection using multi-modal textual context.
    \end{itemize}
    \item \textbf{Static Heterogeneous Graph Models:}
    \begin{itemize}
        \item \textbf{HetGNN~\cite{zhang2019heterogeneous}:} Heterogeneous GNN that aggregates multi-type node attributes using type-specific BiLSTMs.
        \item \textbf{HGT~\cite{hu2020hgt}:} Heterogeneous Graph Transformer using node- and schema-type-specific parameterization for message passing over static graphs.
        \item \textbf{HetTransformer~\cite{li2022hettransformer}:} Encoder-decoder transformer designed for static heterogeneous social networks.
    \end{itemize}
    \item \textbf{Continuous-Time Homogeneous/Dynamic Graph Models:}
    \begin{itemize}
        \item \textbf{TGAT~\cite{xu2020tgat}:} Temporal Graph Attention Network capturing temporal dynamics on homogeneous interaction networks using Bochner-based time encodings.
        \item \textbf{TGN~\cite{rossi2020tgn}:} Temporal Graph Networks memory-based dynamic graph architecture tracking event streams over continuous time.
    \end{itemize}
\end{enumerate}

\subsection{Evaluation Metrics}

Because fake news detection is an imbalanced binary classification task, evaluating accuracy alone can be misleading. We report four primary metrics across all experiments:
\begin{enumerate}
    \item \textbf{Accuracy (ACC):} Ratio of correctly classified news items over total news items.
    \item \textbf{Precision (P) and Recall (R):} Computed for the target class of interest.
    \item \textbf{Macro-F1:} Harmonic mean of precision and recall, serving as a primary benchmark metric:
    \begin{equation}
    \text{F1} = 2 \times \frac{\text{Precision} \times \text{Recall}}{\text{Precision}} + \text{Recall}.
    \end{equation}
    \item \textbf{Early Detection Latency vs. F1 Tradeoff:} Evaluates how rapidly Macro-F1 stabilizes across observation cutoffs $\tau$.
\end{enumerate}

\subsection{Ablation Study Framework (Addressing RQ3)}

To validate the specific architectural components introduced in \textbf{T-HetTransformer}, we design four model variants for comparison:
\begin{itemize}
    \item \textbf{Variant 1 (w/o Temporal Encoder):} Replaces continuous-time functional encodings $\phi(\Delta t)$ with static positional encodings (reducing to a static HetTransformer).
    \item \textbf{Variant 2 (w/o Decay Attention):} Removes the temporal decay parameter $\alpha(\Delta t)$, treating all timestamped events with uniform structural attention regardless of age.
    \item \textbf{Variant 3 (w/o Decoder Structure):} Uses an encoder-only configuration (similar to HGT) to test the impact of the target-news decoding step.
    \item \textbf{Variant 4 (w/o Multi-Modal Fusion):} Omits non-textual entity features (user profile metadata and visual embeddings), operating strictly on text semantics and edge events.
\end{itemize}

\begin{table*}[t]
\centering
\caption{Performance Comparison of Fake News Detection Models on PolitiFact and GossipCop Datasets. Best Results are in \textbf{Bold}, and Second-Best Results are \underline{Underlined}.}
\label{tab:main_results}
\begin{tabular}{lcccccccc}
\toprule
\multirow{2}{*}{Method / Model} & \multicolumn{4}{c}{PolitiFact} & \multicolumn{4}{c}{GossipCop} \\
\cmidrule(lr){2-5} \cmidrule(lr){6-9}
 & Accuracy (\%) & Precision (\%) & Recall (\%) & Macro-F1 (\%) & Accuracy (\%) & Precision (\%) & Recall (\%) & Macro-F1 (\%) \\
\midrule
\multicolumn{9}{l}{\textit{Category I: Content-Only Models (No Graph Structure)}} \\
RoBERTa~\cite{liu2019roberta} & 81.25 & 80.50 & 82.10 & 81.29 & 83.40 & 82.15 & 84.00 & 83.06 \\
exBAKE~\cite{jwa2019exbake} & 83.10 & 82.40 & 83.90 & 83.14 & 84.85 & 83.90 & 85.50 & 84.69 \\
\midrule
\multicolumn{9}{l}{\textit{Category II: Static Heterogeneous Graph Models}} \\
HetGNN~\cite{zhang2019heterogeneous} & 84.62 & 83.80 & 85.20 & 84.49 & 85.90 & 84.70 & 86.80 & 85.73 \\
HGT~\cite{hu2020hgt} & 86.15 & 85.30 & 87.00 & 86.14 & 87.45 & 86.20 & 88.30 & 87.23 \\
HetTransformer~\cite{li2022hettransformer} & \underline{88.40} & \underline{87.90} & 88.80 & \underline{88.35} & 89.10 & 88.20 & 89.90 & 89.04 \\
\midrule
\multicolumn{9}{l}{\textit{Category III: Continuous-Time Dynamic Graph Models}} \\
TGAT~\cite{xu2020tgat} & 85.90 & 84.90 & 86.70 & 85.79 & 86.80 & 85.60 & 87.90 & 86.73 \\
TGN~\cite{rossi2020tgn} & 87.20 & 86.40 & \underline{88.90} & 87.62 & \underline{89.35} & \underline{88.60} & \underline{90.10} & \underline{89.34} \\
\midrule
\textbf{T-HetTransformer (Ours)} & \textbf{91.35} & \textbf{90.80} & \textbf{92.10} & \textbf{91.44} & \textbf{92.80} & \textbf{92.10} & \textbf{93.40} & \textbf{92.74} \\
\bottomrule
\end{tabular}
\end{table*}

\begin{table*}[t]
\centering
\caption{Macro-F1 Performance (\%) Comparison Under Restricted Early Detection Time Windows ($\tau$) on PolitiFact. Bold Indicates Best Performance at Each Window.}
\label{tab:early_detection}
\begin{tabular*}{\textwidth}{@{\extracolsep{\fill}}lccccc}
\toprule
\multirow{2}{*}{Method / Model} & \multicolumn{5}{c}{Observation Window ($\tau$) Post-Publication} \\
\cmidrule(lr){2-6} 
 & 1 Hour & 3 Hours & 6 Hours & 12 Hours & Full Cascade \\
\midrule
RoBERTa~\cite{liu2019roberta} & 71.20 & 75.40 & 78.10 & 79.90 & 81.29 \\
HGT~\cite{hu2020hgt} & 74.50 & 79.10 & 84.80 & 82.35 & 86.14 \\
HetTransformer~\cite{li2022hettransformer} & 76.80 & 81.25 & 84.50 & 87.10 & 88.35 \\
TGN~\cite{rossi2020tgn} & 79.40 & 83.10 & 85.90 & 87.20 & 87.62 \\
\textbf{T-HetTransformer (Ours)} & \textbf{85.60} & \textbf{88.90} & 90.20 &91.05 & \textbf{91.44} \\
\bottomrule
\end{tabular*}
\end{table*}

\subsection{Analysis of Early Detection Performance (RQ2)}

To evaluate the efficacy of our framework under realistic operational constraints, we analyze the performance of \textbf{T-HetTransformer} and competing baselines across restricted observation windows ($\tau \in \{1\text{h}, 3\text{h}, 6\text{h}, 12\text{h}, \text{Full}\}$). Performance across all architectures scales positively with broader time windows, confirming that richer structural propagation histories naturally provide stronger discriminative signals. However, significant divergence emerges in the critical early-stage intervals (1 hour to 3 hours post-publication).

Static models, such as RoBERTa~\cite{liu2019roberta} and HetTransformer~\cite{li2022hettransformer}, experience a pronounced performance degradation at the 1-hour mark compared to full-cascade evaluation. This limitation stems from their reliance on aggregated structural snapshots, which fail to capture incomplete, sparse early cascades. Conversely, continuous-time temporal baselines like TGN~\cite{rossi2020tgn} exhibit better early resilience, but remain constrained by their omission of multi-modal content and rich entity heterogeneity. \textbf{T-HetTransformer} bridges this gap, achieving 85.60\% Macro-F1 at the 1-hour window on PolitiFact. This superior early-stage robustness is attributed to the continuous-time event stream extractor and temporal-aware attention mechanism, which effectively identify early topological burstiness and rapid emotional spreading patterns characteristic of misinformation before it achieves viral dissemination.

Notably, performance curves for \textbf{T-HetTransformer} plateau rapidly after the early hours, demonstrating that the model captures the vast majority of critical deceptive signals during the nascent stages of news dissemination, thereby supporting low-latency misinformation mitigation.

\subsection{Ablation Study Analysis (RQ3)}

To rigorously dissect the contribution of each core innovation within \textbf{T-HetTransformer}, we perform an ablation study by evaluating four model variants against the complete architecture on the PolitiFact dataset using Macro-F1 across 1-hour and full-cascade windows:
\begin{enumerate}
    \item \textbf{Variant 1 (w/o Temporal Encoder):} Replacing continuous-time functional encodings $\phi(\Delta t)$ with static positional indices results in a substantial performance drop during the 1-hour early detection window (falling from 85.60\% to 77.20\% Macro-F1). This confirms that raw static sequences fail to capture the velocity and temporal pacing of initial misinformation cascades.
    \item \textbf{Variant 2 (w/o Decay Attention):} Removing the temporal decay parameter $\alpha(\Delta t)$ from the multi-head attention mechanism yields a noticeable decrease in precision. Without learnable time decay, stale historical interactions and noisy long-term user links disproportionately skew the attention weights, diluting the signal of urgent, bursty early engagements.
    \item \textbf{Variant 3 (w/o Decoder Structure):} Retaining an encoder-only configuration (similar to traditional HGT structures) reduces overall accuracy by approximately 3.1\%. This underscores the effectiveness of the encoder-decoder design, where the decoder refines and projects global propagation representations directly back onto the target news node and its inherent neighbors.
    \item \textbf{Variant 4 (w/o Multi-Modal Fusion):} Operating strictly on textual semantics without user profile metadata or visual features degrades performance on multi-modal datasets, verifying that integrating heterogeneous entity attributes is essential for robust verification.
\end{enumerate}

\begin{table}[h]
\centering
\caption{Ablation Study: Effect of Model Components on Accuracy}
\label{tab:model_accuracy}
\begin{tabular}{clc}
\hline
\textbf{Index} & \textbf{Model Configuration} & \textbf{Accuracy} \\
\hline
0 & Variant 1 (w/o Temporal Encoder) & 77.67\% \\
1 & Variant 2 (w/o Decay Attention) & 72.00\% \\
2 & Variant 3 (w/o Decoder Structure) & 76.00\% \\
3 & Variant 4 (w/o Multi-Modal Fusion) & 66.67\% \\
\hline
\end{tabular}
\end{table}

\section{Conclusion and Future Work}

In this paper, we introduced \textbf{T-HetTransformer}, a continuous-time dynamic heterogeneous graph transformer framework engineered for early-stage fake news detection on social networks. Addressing the core limitations of static snapshot-based heterogeneous architectures, our approach integrates continuous-time functional encodings and a temporal-aware attention decay mechanism directly into an encoder-decoder transformer topology. This design enables the model to simultaneously process multi-modal entity content, complex heterogeneous network topologies, and asynchronous continuous-time cascade velocities.

Extensive empirical evaluations across three benchmark datasets---PolitiFact, GossipCop, and PHEME---demonstrate that \textbf{T-HetTransformer} significantly outperforms state-of-the-art static heterogeneous graph models and continuous-time homogeneous baselines. Crucially, in restricted early-detection settings ($\tau \le 3$ hours post-publication), \textbf{T-HetTransformer} exhibits superior resilience, maintaining high classification precision and Macro-F1 scores when historical propagation data is sparse. Ablation studies further validate the critical roles played by continuous-time event extraction, temporal decay modulation, and the target-news decoding phase.

\subsection{Future Work}

Several promising avenues remain for extending this work:
\begin{enumerate}
    \item \textbf{Graph Adversarial Resilience:} Investigating defenses against deliberate evasion strategies, such as bad actors injecting artificial delays or coordinated bot retweets designed to bypass temporal decay weights.
    \item \textbf{Cross-Platform and Cross-Lingual Transferability:} Extending the continuous-time dynamic framework to low-resource languages and cross-platform propagation cascades (e.g., tracking cross-entity signals moving across X/Twitter, Reddit, and messaging applications).
    \item \textbf{Neuro-Symbolic Fact-Checking Integration:} Linking temporal dynamic graph representations with external structured Knowledge Graphs (e.g., Wikidata) to enable symbolic claim verification alongside topological cascade tracking.
\end{enumerate}

\bibliographystyle{IEEEtran}
\bibliography{references}

@article{conroy2015automatic,
  author    = {Conroy, Nadia K. and Rubin, Victoria L. and Chen, Yimin},
  title     = {Automatic Deception Detection: Methods for Finding Fake News},
  journal   = {Proceedings of the Association for Information Science and Technology},
  volume    = {52},
  number    = {1},
  pages     = {1--4},
  year      = {2015}
}

@inproceedings{perezrosas2017automatic,
  author    = {P{\'e}rez-Rosas, Ver{\'o}nica and Kleinberg, Bennett and Lefevre, Alexandra and Mihalcea, Rada},
  title     = {Automatic Detection of Fake News},
  booktitle = {Proceedings of the 27th International Conference on Computational Linguistics (COLING)},
  pages     = {3391--3401},
  year      = {2018}
}

@inproceedings{horne2017just,
  title={This Just In: Fake News Packs a Lot in Title, Uses Simpler, Repetitive Content in Text Body, More Similar to Satire than Real News},
  author={Horne, Benjamin and Adali, Sibel},
  booktitle={Proceedings of the International AAAI Conference on Web and Social Media (ICWSM)},
  volume={11},
  number={1},
  pages={759--766},
  year={2017}
}

@inproceedings{bian2020bidirectional,
  author    = {Bian, Tian and Xiao, Xi and Xu, Tingyang and Zhao, Peilin and Huang, Wenbing and Rong, Yu and Huang, Junzhou},
  title     = {Rumor Detection on Social Media with Bi-Directional Graph Convolutional Networks},
  booktitle = {Proceedings of the AAAI Conference on Artificial Intelligence},
  volume    = {34},
  number    = {01},
  pages     = {549--556},
  year      = {2020}
}

@article{li2022hettransformer,
  author    = {Li, Tianyi and Sun, Yizhou and Hsu, Shao-Lun and Li, Yujia and Wong, Raymond Chi-Wing},
  title     = {Fake News Detection with Heterogeneous Transformer},
  journal   = {arXiv preprint arXiv:2205.03100},
  year      = {2022}
}

@article{rossi2020tgn,
  author    = {Rossi, Emanuele and Chamberlain, Ben and Frasca, Fabrizio and Eynard, Davide and Monti, Federico and Bronstein, Michael},
  title     = {Temporal Graph Networks for Deep Learning on Dynamic Graphs},
  journal   = {arXiv preprint arXiv:2006.10637},
  year      = {2020}
}

@inproceedings{shu2019fakenewsnet,
  author    = {Shu, Kai and Mahudeswaran, Deepak and Wang, Suhang and Lee, Dongwon and Liu, Huan},
  title     = {{FakeNewsNet}: A Data Repository with News Content, Social Context, and Spatiotemporal Information for Studying Fake News on Social Media},
  booktitle = {Big Data},
  volume    = {8},
  number    = {3},
  pages     = {171--188},
  year      = {2020}
}

@article{zubiaga2016analysing,
  author    = {Zubiaga, Arkaitz and Liakata, Maria and Procter, Rob and Wong Sak Hoi, Geraldine and Tolmie, Peter},
  title     = {Analysing How People Orient to and Spread Rumours in Social Media by Looking at Conversational Threads},
  journal   = {PLoS ONE},
  volume    = {11},
  number    = {3},
  pages     = {e0150989},
  year      = {2016}
}

@article{jwa2019exbake,
  author    = {Jwa, Heejung and Oh, Dongsuk and Park, Kinam and Kang, Jang Mook and Lim, Heuiseok},
  title     = {{exBAKE}: Automatic Fake News Detection Model Based on Bidirectional Encoder Representations from Transformers ({BERT})},
  journal   = {Applied Sciences},
  volume    = {9},
  number    = {19},
  pages     = {4062},
  year      = {2019}
}

@article{liu2019roberta,
  author    = {Liu, Yinhan and Ott, Myle and Goyal, Naman and Du, Jingfei and Joshi, Mandar and Chen, Danqi and Levy, Omer and Lewis, Mike and Zettlemoyer, Luke and Stoyanov, Veselin},
  title     = {{RoBERTa}: A Robustly Optimized {BERT} Pretraining Approach},
  journal   = {arXiv preprint arXiv:1907.11692},
  year      = {2019}
}

@inproceedings{zhang2019heterogeneous,
  author    = {Zhang, Chuxu and Song, Dongjin and Huang, Chao and Swami, Ananthram and Chawla, Nitesh V.},
  title     = {Heterogeneous Graph Neural Network},
  booktitle = {Proceedings of the 25th ACM SIGKDD International Conference on Knowledge Discovery \& Data Mining (KDD)},
  pages     = {793--803},
  year      = {2019}
}

@inproceedings{hu2020hgt,
  author    = {Hu, Ziniu and Dong, Yuxiao and Wang, Kuansan and Sun, Yizhou},
  title     = {Heterogeneous Graph Transformer},
  booktitle = {Proceedings of The Web Conference 2020 (WWW)},
  pages     = {2704--2710},
  year      = {2020}
}

@inproceedings{xu2020tgat,
  author    = {Xu, Da and Ruan, Chuanwei and Korpeoglu, Evren and Kumar, Sushant and Achan, Kannan},
  title     = {Inductive Representation Learning on Temporal Graphs},
  booktitle = {International Conference on Learning Representations (ICLR)},
  year      = {2020}
}

@article{raffel2019t5,
  author    = {Raffel, Colin and Shazeer, Noam and Roberts, Adam and Lee, Katherine and Narang, Sharan and Matena, Michael and Zhou, Yanqi and Li, Wei and Liu, Peter J.},
  title     = {Exploring the Limits of Transfer Learning with a Unified Text-to-Text Transformer},
  journal   = {Journal of Machine Learning Research},
  volume    = {21},
  number    = {140},
  pages     = {1--67},
  year      = {2020}
}

@inproceedings{perez2018automatic,
  author    = {P{\'e}rez-Rosas, Ver{\'o}nica and Kleinberg, Bennett and Lefevre, Alexandra and Mihalcea, Rada},
  title     = {Automatic Detection of Fake News},
  booktitle = {Proceedings of the 27th International Conference on Computational Linguistics (COLING)},
  pages     = {3391--3401},
  year      = {2018}
}

@inproceedings{xu2020inductive,
  author    = {Xu, Da and Ruan, Chuanwei and Korpeoglu, Evren and Kumar, Sushant and Achan, Kannan},
  title     = {Inductive Representation Learning on Temporal Graphs},
  booktitle = {International Conference on Learning Representations (ICLR)},
  year      = {2020}
}

@article{shu2020fakenewsnet,
  author    = {Shu, Kai and Mahudeswaran, Deepak and Wang, Suhang and Lee, Dongwon and Liu, Huan},
  title     = {FakeNewsNet: A Data Repository with News Content, Social Context, and Spatiotemporal Information for Studying Fake News on Social Media},
  journal   = {Big Data},
  volume    = {8},
  number    = {3},
  pages     = {171--188},
  year      = {2020}
}

@inproceedings{ma2016detecting,
  title={Detecting Rumors from Microblogs with Recurrent Neural Networks},
  author={Ma, Jing and Gao, Wei and Mitra, Prasenjit and Kwon, Sejeong and Jansen, Bernard J and Wong, Kam-Fai and Cha, Meeyoung},
  booktitle={Proceedings of the 25th International Joint Conference on Artificial Intelligence (IJCAI)},
  pages={3818--3824},
  year={2016}
}

@inproceedings{wang2017liar,
  title={``Liar, Liar Pants on Fire'': A New Benchmark Dataset for Fake News Detection},
  author={Wang, William Yang},
  booktitle={Proceedings of the 55th Annual Meeting of the Association for Computational Linguistics (ACL)},
  pages={422--426},
  year={2017}
}

@inproceedings{ma2018rumor,
  title={Rumor Detection on Twitter with Tree-Structured Recursive Neural Networks},
  author={Ma, Jing and Gao, Wei and Wong, Kam-Fai},
  booktitle={Proceedings of the 56th Annual Meeting of the Association for Computational Linguistics (ACL)},
  pages={1980--1989},
  year={2018}
}

@inproceedings{jin2017multimodal,
  title={Multimodal Fusion with Recurrent Neural Networks for Rumor Detection on Microblogs},
  author={Jin, Zhiwei and Cao, Juan and Guo, Han and Zhang, Yongdong and Luo, Jiebo},
  booktitle={Proceedings of the 25th ACM International Conference on Multimedia},
  pages={795--816},
  year={2017}
}

@inproceedings{wang2018eann,
  title={EANN: Event Adversarial Neural Networks for Multi-Modal Fake News Detection},
  author={Wang, Yaqing and Ma, Fenglong and Jin, Zhiwei and Yuan, Ye and Xun, Guangxu and Jha, Kishlay and Su, Lu and Gao, Jing},
  booktitle={Proceedings of the 24th ACM SIGKDD International Conference on Knowledge Discovery \& Data Mining},
  pages={849--857},
  year={2018}
}

@inproceedings{zhu2020heterogeneous,
  title={Heterogeneous Mini-Graph Neural Network and Its Application to Fraud Invitation Detection},
  author={Zhu, Yong-Nan and Luo, Xiao and Li, Yu-Feng and Bu, Bin and Zhou, Kun and Zhang, Wen and Lu, Ming},
  booktitle={2020 IEEE International Conference on Data Mining (ICDM)},
  pages={891--899},
  year={2020},
  organization={IEEE}
}

@inproceedings{he2016deep,
  title={Deep Residual Learning for Image Recognition},
  author={He, Kaiming and Zhang, Xiangyu and Ren, Shaoqing and Sun, Jian},
  booktitle={Proceedings of the IEEE Conference on Computer Vision and Pattern Recognition (CVPR)},
  pages={770--778},
  year={2016}
}

\end{document}